%% file: main.tex
\pdfoutput=1
\documentclass[10pt,twocolumn,letterpaper]{article}

\usepackage{preprint}
\input{preamble}

\definecolor{linkblue}{rgb}{0.21,0.49,0.74}
\usepackage[breaklinks,colorlinks,allcolors=linkblue]{hyperref}
\hypersetup{
    pdftitle={GUTooth: 3D Teeth Segmentation via Geometric Unwrapping},
    pdfauthor={Wangyang Xu, Xin Qiao, Chenyou Wan, Kun Qi, Chenyang Ge, Shaoyi Du}
}

\title{GUTooth: 3D Teeth Segmentation via Geometric Unwrapping}

\author{
{\large Wangyang Xu$^{1}$\quad
Xin Qiao$^{1}$\quad
Chenyou Wan$^{2}$\quad
Kun Qi$^{3}$\quad
Chenyang Ge$^{1}$\quad
Shaoyi Du$^{1}$}\\[4pt]
{\small $^{1}$National Key Laboratory of Human-Machine Hybrid Augmented Intelligence,}\\[-1pt]
{\small Institute of Artificial Intelligence and Robotics, Xi'an Jiaotong University, Xi'an, China}\\
{\small $^{2}$School of Reliability and Systems Engineering, Beihang University, Beijing, China}\\
{\small $^{3}$Key Laboratory of Shaanxi Province for Craniofacial Precision Medicine Research,}\\[-1pt]
{\small College of Stomatology, Xi'an Jiaotong University, Xi'an, China}\\[2pt]
{\tt\small mghus@stu.xjtu.edu.cn}
}

\begin{document}
\maketitle
\input{sec/0_abstract}
\input{sec/1_intro}
\input{sec/2_related_work}
\input{sec/3_method}
\input{sec/4_experiments}
\input{sec/5_conclusion}

{
    \small
    \bibliographystyle{ieeenat_fullname}
    \bibliography{main}
}

\end{document}

%% file: preamble.tex
\usepackage{algorithm}
\usepackage{algpseudocode}

%% file: sec/0_abstract.tex
\begin{abstract}
Accurate 3D tooth segmentation can support orthodontic assessment and digital treatment planning. 
However, balancing full-arch context, fine boundary details, and computational cost remains challenging for direct 3D and multi-view methods. 
To address these challenges, we propose GUTooth, which combines single-image prediction with supervision on the original dental surface. 
Specifically, we introduce Boundary-Relaxed Geometric Encoding (BRGE) to construct a low-distortion normal map of the full arch together with original-surface correspondences.
The resulting correspondences further support instance matching and mask supervision at sampled original vertices, reducing the influence of local compression on training. 
Built on SAM2, the network automatically predicts tooth instances and identities from the normal map. 
Experiments show that GUTooth outperforms the evaluated methods on Teeth3DS and transfers effectively to 3D-IOSSeg without target-dataset training.
Code and pretrained models are available at \url{https://github.com/MGHus4473/GUTooth}.
\end{abstract}

%% file: sec/1_intro.tex
\section{Introduction}
\label{sec:intro}

Intraoral scanning provides detailed surface models of the dentition for digital dental analysis.
Tooth-level measurements for orthodontic assessment require separating individual teeth from the surrounding tissues~\cite{Krenmayr_2024_JIIM}.
The segmented tooth models can be manipulated independently, supporting applications such as tooth movement simulation and virtual treatment planning~\cite{BenHamadou_2023_Challenge}.
However, dental crowding, misalignment, and tight interproximal contacts can make it difficult to delineate individual tooth boundaries accurately~\cite{Woo_2023_SO}.

\begin{figure}[t]
    \centering
    \includegraphics[width=\linewidth]{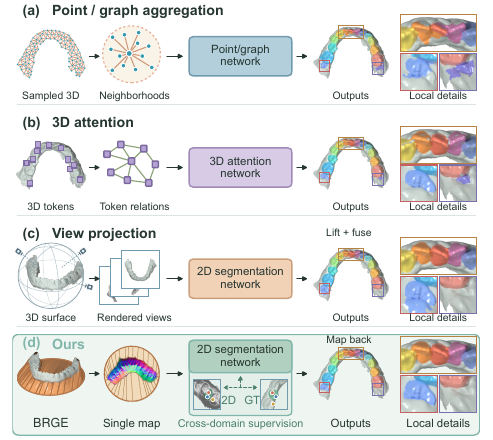}
    \caption{\textbf{Different perception routes for 3D tooth segmentation.}
    (a) Point- and graph-based networks aggregate geometric features within local neighborhoods.
    (b) Attention-based 3D networks model interactions among surface features.
    (c) Rendered views are segmented and fused back onto the surface.
    (d) GUTooth uses BRGE to form a single image for segmentation, with cross-domain supervision on the original surface.}
    \label{fig:intro_perception}
\end{figure}

To address these challenges, research on 3D tooth segmentation has developed along several technical directions.
Early approaches used geometric criteria to separate teeth, but indistinct boundaries and user-specified constraints may limit their practical applicability~\cite{Zou_2015_CBM}.
Deep neural networks instead learn task-specific representations from annotated dental scans through different perception routes, as illustrated in Fig.~\ref{fig:intro_perception}a--c.
A common strategy is to learn these representations by aggregating geometric features within local neighborhoods, as in point- and graph-based networks~\cite{Qi_2017_NeurIPS,Krenmayr_2024_JIIM}.
However, local aggregation alone may blur boundary features while providing limited dental-arch context for distinguishing geometrically similar teeth~\cite{Gong_2021_AAAI}.
Attention-based 3D models capture broader context~\cite{Xiong_2023_MICCAI}, while dense global interactions can incur substantial computational cost~\cite{Zhang_2022_CVPR_PatchFormer}.
Multi-view methods aggregate features from 2D projections to transfer learned visual priors~\cite{Huang_2024_MICCAI} and complement geometric features in hybrid architectures~\cite{Xi_2025_CVPR}.
Yet broad surface coverage can require repeated processing of overlapping views~\cite{Lu_2026_AAAI}.
Occlusion and viewing variations further complicate the aggregation of informative observations~\cite{Robert_2022_CVPR}.
Overall, efficiently integrating fine boundary details with full-arch context remains a challenge across these approaches.

This motivates a compact surface representation that supports joint modeling of tooth-boundary details and full-arch structure.
Organizing surface cues in a single image also allows pretrained visual models to support tooth segmentation and identification.
For surfaces with disk topology, surface parameterization provides a geometric basis for such a representation~\cite{Sawhney_2017_TOG,Zhang_2020_GM}.
In practice, holes, non-manifold connections, and spurious handles in acquired dental meshes complicate this mapping~\cite{Floater_2003_MVC,Sawhney_2017_TOG}.
Moreover, fixing irregular mesh boundaries to prescribed planar contours can introduce nonuniform distortion and compress regions containing fine details.
Under uniform pixel sampling, these compressed regions contribute fewer samples to instance matching and mask supervision.

To address these issues, we propose GUTooth, which couples single-image prediction with supervision on the original dental surface, as illustrated in Fig.~\ref{fig:intro_perception}d.
Specifically, we introduce Boundary-Relaxed Geometric Encoding (BRGE), which constructs a single geometric image of the full arch while maintaining correspondences to the original surface.
It relaxes the proxy boundary during unwrapping to reduce distortion and encodes normals sampled from the original mesh.
These correspondences further support instance matching and mask supervision at sampled original vertices, reducing the influence of local compression on training.
Built on SAM2, the network automatically predicts tooth instances and identities from this normal map without manual prompts.

Our main contributions are summarized below.
\begin{itemize}
    \item We develop BRGE, which combines boundary-relaxed proxy parameterization with original-surface normal encoding to construct a single full-arch image and surface correspondences. 

    \item We formulate instance matching and mask supervision at sampled original vertices, using surface-to-image correspondences to reduce the influence of local compression on training.

    \item Experiments demonstrate improved tooth and boundary segmentation on Teeth3DS~\cite{BenHamadou_2023_Challenge} and effective transfer to 3D-IOSSeg~\cite{Li_2024_CBM} without target-dataset training.
\end{itemize}

\begin{figure*}[!t]
    \centering
    \includegraphics[width=\textwidth]{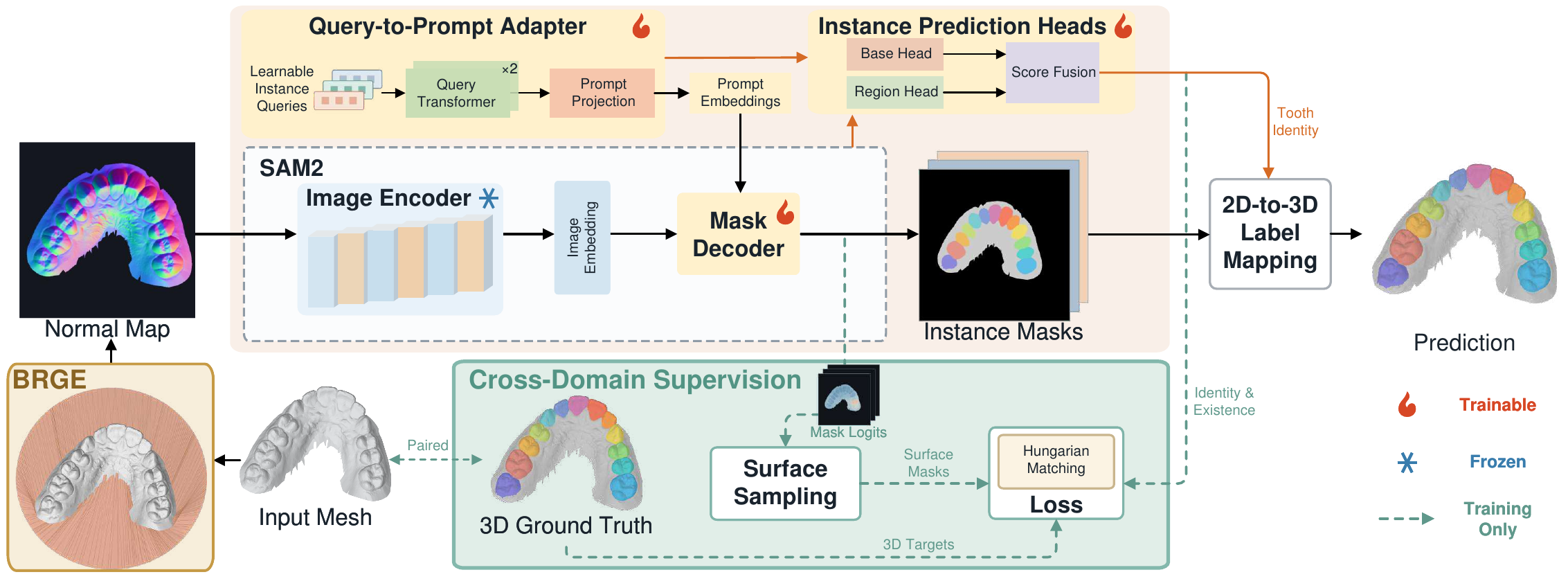}
    \caption{\textbf{Overview of GUTooth.}
    BRGE constructs a normal map and surface correspondences from the dental mesh, and SAM2 predicts instance masks from the image using learned prompts.
    Instance prediction heads assign tooth identities, and both outputs are mapped back to the original mesh.
    During training, instance matching and mask supervision are performed at sampled original-surface points.}
    \label{fig:method_overview}
\end{figure*}

%% file: sec/2_related_work.tex
\section{Related Work}
\label{sec:related_work}

\subsection{3D Dental Segmentation}
\label{sec:related_dental}
Early dental segmentation methods partitioned surfaces using curvature~\cite{Yuan_2010_IJBI}, morphological skeletons~\cite{Wu_2014_CG}, or interactive harmonic fields~\cite{Zou_2015_CBM}.
PointNet~\cite{Qi_2017_CVPR} and PointNet++~\cite{Qi_2017_NeurIPS} provided foundations for learning directly from point sets through global pooling and hierarchical neighborhood aggregation, respectively.
For dental geometry, iMeshSegNet combines multiscale EdgeConv features with global context~\cite{Wu_2022_TMI}, while TSGCNet processes coordinates and normals in separate graph-convolutional streams~\cite{Zhang_2021_CVPR}.
To capture broader context, TSegFormer models dependencies across teeth through attention~\cite{Xiong_2023_MICCAI}, DilatedToothSegNet samples more distant graph neighbors~\cite{Krenmayr_2024_JIIM}, and HiCA exchanges information across feature streams before fusion~\cite{Li_2025_TNNLS}.
At the instance level, TSegNet uses centroid-guided proposals~\cite{Cui_2021_MIA}, whereas ToothGroupNet groups points using predicted offsets and then refines their segmentation within local tooth crops~\cite{BenHamadou_2023_Challenge}.

Image representations have also been explored for dental segmentation.
CrossTooth retains more tooth-gingiva boundary vertices through curvature-aware downsampling and augments sampled point features with multi-view image features~\cite{Xi_2025_CVPR}.
Zhang et al.~\cite{Zhang_2020_GM} mapped dental meshes to a rectangular harmonic parameter domain for image-based segmentation.
Their pipeline uses manually preprocessed meshes with disk topology and refines the segmentation after mapping image predictions back to the surface.
IOSSAM guides SAM segmentation across views using occlusal-view predictions and crown-length priors~\cite{Huang_2024_MICCAI}, while 3DTeethSAM adapts SAM2 with learned prompts to reconstruct tooth instances from multiple view predictions~\cite{Lu_2026_AAAI}.
Our framework combines a single-image representation of the full dental arch with original-surface training for joint tooth segmentation and identification.

\subsection{Geometric Unwrapping}
\label{sec:related_unwrapping}


Geometric unwrapping maps a 3D surface to a planar domain, retaining surface correspondences for image-based processing~\cite{Floater_2005_Parameterization}.
Tutte's embedding~\cite{Tutte_1963_PLMS} and mean value coordinates (MVC)~\cite{Floater_2003_MVC} use uniform and mean-value positive weights, respectively, with fixed convex boundaries to obtain foldover-free maps on valid triangulated disks.
Cotangent harmonic maps use geometry-dependent weights that can be negative, so injectivity is not guaranteed~\cite{Desbrun_2002_CGF,Floater_2005_Parameterization}.
Least squares conformal maps~\cite{Levy_2002_TOG} minimize conformal energy under selectable boundary constraints.
Scalable Locally Injective Mappings~\cite{Rabinovich_2017_TOG} optimizes distortion while preserving local injectivity.
Auxiliary-domain methods relax boundary constraints, with the Simplicial Complex Augmentation Framework~\cite{Jiang_2017_TOG} using a scaffold and orientation constraints to enforce global bijectivity.
Boundary First Flattening~\cite{Sawhney_2017_TOG} controls conformal flattening through prescribed boundary scale factors or turning angles.

Neural approaches also learn surface-to-UV mappings, with the Flatten Anything Model using bidirectional cycles for free-boundary parameterization without mesh connectivity~\cite{Zhang_2024_NeurIPS}.
Nuvo~\cite{Srinivasan_2024_ECCV} learns continuous UV mappings and chart assignments over visible 3D samples, whereas FlexPara~\cite{Zhao_2026_TPAMI} supports global and multi-chart parameterization through adaptive chart assignment.
However, per-shape optimization can be computationally expensive, and geometric distortion may remain~\cite{Zhang_2024_NeurIPS,Zhao_2026_TPAMI}.
Building on auxiliary-domain parameterization~\cite{Jiang_2017_TOG}, BRGE constrains the outer boundary of an auxiliary annulus, allowing the proxy boundary to adjust during MVC unwrapping.
This produces a single geometric image with reduced boundary-induced distortion and correspondences to the original surface.

\subsection{Segment Anything Model}
\label{sec:related_sam}
Image-based surface representations offer a route to transferring visual priors from 2D foundation models to 3D segmentation.
The Segment Anything Model (SAM) learns promptable image segmentation from large-scale mask annotations~\cite{Kirillov_2023_ICCV}.
SAM2 extends this formulation to images and videos through a unified architecture with streaming memory~\cite{Ravi_2025_ICLR}.
MedSAM adapts SAM to annotated medical images~\cite{Ma_2024_NC}, whereas HQ-SAM introduces a learnable output token and feature fusion to improve mask details~\cite{Ke_2023_NeurIPS}.

For intraoral scans, IOSSAM learns category-related prompts from occlusal bounding-box annotations and uses the resulting segmentation and crown-length priors to prompt additional dental views~\cite{Huang_2024_MICCAI}.
3DTeethSAM adapts SAM2 with a prompt embedding generator, mask refinement and classification modules, and deformable attention in the image encoder~\cite{Lu_2026_AAAI}.
Our approach transfers pretrained segmentation priors to a single geometric image of the full dental arch, with learning guided by matching and supervision on the original surface.

%% file: sec/3_method.tex
\section{Method}
\label{sec:method}

\subsection{Overview}
\label{sec:method_overview}
GUTooth couples single-image prediction with original-surface supervision to jointly model local tooth geometry and full-arch structure, as illustrated in Fig.~\ref{fig:method_overview}.
Given a dental mesh $\mathcal{M}=(\mathcal{V},\mathcal{F})$, with vertices $\mathcal{V}$ and faces $\mathcal{F}$, Boundary-Relaxed Geometric Encoding (BRGE) constructs a normal map $\mathbf{I}$ and a surface-to-image correspondence $\phi$.
The module builds a geometric proxy, unwraps it under relaxed boundary constraints, and encodes normals sampled from the original surface.
The segmentation network then predicts candidate tooth masks and their identities from $\mathbf{I}$.
During training, $\phi$ allows instance matching and mask supervision to be evaluated at sampled original vertices using the 3D annotations.
At inference, mask logits are sampled through $\phi$ to assign tooth instances and their predicted identities to retained original vertices.

\subsection{Boundary-Relaxed Geometric Encoding}
\label{sec:bru}
BRGE uses a proxy for planar layout while obtaining geometric attributes from the original surface.
It produces $\mathbf{I}$ and $\phi$ through proxy construction, boundary-relaxed parameterization, and original-surface encoding.

\textbf{Proxy construction.}
Dense triangulations and non-manifold connections complicate unwrapping and increase its computational cost.
BRGE therefore constructs a simplified, cleaned proxy $\mathcal{M}_p=(\mathcal{V}_p,\mathcal{F}_p)$ from $\mathcal{M}$.
Artificial base regions identified by planarity and coarse triangulation are first removed, followed by quadric error metric (QEM) simplification~\cite{Garland_1997_SIGGRAPH} with a target of 16,000 faces.
After removing degenerate and duplicate faces and splitting non-manifold connections~\cite{Attene_2013_CSUR}, we retain the connected component with the largest surface area as $\mathcal{M}_p$.

\begin{figure}[!t]
    \centering
    \includegraphics[width=\linewidth]{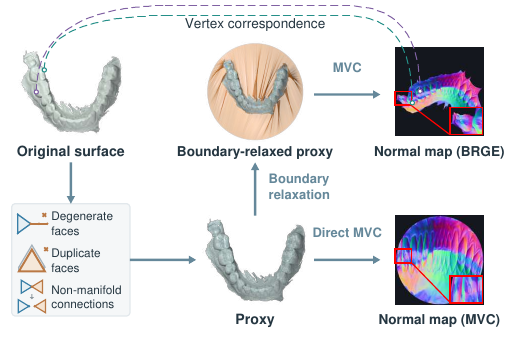}
    \caption{\textbf{Boundary-relaxed geometric encoding.}
    The same proxy is unwrapped with boundary relaxation (top) or Direct MVC (bottom).
    Dashed curves indicate original-vertex-to-image correspondences, and red boxes mark enlarged regions.}
    \label{fig:intro_unwrapping}
\end{figure}

\textbf{Boundary-relaxed parameterization.}
Fixing the irregular proxy boundary to a prescribed planar contour can introduce nonuniform distortion across the dental surface.
We therefore attach an auxiliary annulus and prescribe planar positions only on its outer boundary~\cite{Jiang_2017_TOG}.
This allows the proxy boundary to adjust jointly with the interior vertices, as illustrated in Fig.~\ref{fig:intro_unwrapping}.
We construct the annulus by pairing vertices on the longest boundary loop of $\mathcal{M}_p$ with vertices on a surrounding circular ring.
Each quadrilateral between the paired loops is split into two triangles.
In the scan reference frame, the ring lies below the mesh and encloses its projection, with angular intervals proportional to the corresponding three-dimensional boundary-edge lengths.
The augmented mesh is denoted by $\widetilde{\mathcal{M}}=(\widetilde{\mathcal{V}},\widetilde{\mathcal{F}})$, with outer-boundary vertex set $\mathcal{B}_o$.
We use MVC weights~\cite{Floater_2003_MVC} for their positivity and efficient computation of planar coordinates through a sparse linear solve.
For adjacent vertices $i$ and $j$, the weights are computed from the augmented three-dimensional geometry as
\begin{equation}
    \setlength\abovedisplayskip{6pt}
    \setlength\belowdisplayskip{6pt}
    w_{ij}=\frac{1}{\|\mathbf{x}_i-\mathbf{x}_j\|}
    \sum_{\substack{f\in\widetilde{\mathcal{F}}\\ i,j\in f}}
    \tan\!\left(\frac{\alpha_i^f}{2}\right),
    \label{eq:bru_weights}
\end{equation}
where $\mathbf{x}_i\in\mathbb{R}^3$ is the position of vertex $i$ and $\alpha_i^f$ is the angle at that vertex in triangle $f$.
The planar coordinates $\mathbf{u}_i\in\mathbb{R}^2$ are obtained by solving the sparse linear system
\begin{equation}
    \setlength\abovedisplayskip{6pt}
    \setlength\belowdisplayskip{6pt}
    \begin{aligned}
    \sum_{j\in\mathcal{N}(i)}w_{ij}(\mathbf{u}_i-\mathbf{u}_j)
        &=\mathbf{0}, &&i\notin\mathcal{B}_o,\\
    \mathbf{u}_i&=\mathbf{c}_i, &&i\in\mathcal{B}_o,
    \end{aligned}
    \label{eq:bru_system}
\end{equation}
where $\mathcal{N}(i)$ is the augmented-mesh neighborhood and $\mathbf{c}_i$ is the prescribed planar coordinate on the circular ring.
The proxy boundary coordinates, including any remaining hole boundaries, are solved jointly with interior coordinates.
Positive MVC weights yield a unique solution when every free vertex is connected to the fixed ring.

\textbf{Normal-map encoding and surface correspondence.}
The planar layout is then converted into a normal map and surface correspondences on a shared image grid.
After removing the auxiliary faces, we align the planar coordinates with the projected proxy.
Uniform scaling yields image coordinates $\bar{\mathbf{u}}_i$ on a $1024\times1024$ grid.
For an original-surface point $\mathbf{x}$, its closest point on the proxy lies in triangle $(i_1,i_2,i_3)$ with barycentric coordinates $\beta_1,\beta_2,\beta_3$.
The surface-to-image correspondence is defined as
\begin{equation}
    \setlength\abovedisplayskip{6pt}
    \setlength\belowdisplayskip{6pt}
    \phi(\mathbf{x})=\sum_{r=1}^{3}\beta_r\bar{\mathbf{u}}_{i_r}.
    \label{eq:bru_correspondence}
\end{equation}
We encode normals directly from the original surface.
Each covered pixel $\mathbf{p}$ is mapped barycentrically to the proxy and then projected onto the original mesh.
Interpolating and normalizing the original vertex normals at this location yields a unit normal $\mathbf{n}(\mathbf{p})$, encoded as $\mathbf{I}(\mathbf{p})=(\mathbf{n}(\mathbf{p})+\mathbf{1})/2$.
If multiple triangles cover a pixel, the first rasterized triangle determines its attributes; uncovered pixels receive a fixed background value.
BRGE thus provides $\mathbf{I}$ as the network input and $\phi$ for associating image predictions with original-surface points during training and 3D inference.

\subsection{Segmentation Network}
\label{sec:tooth_segmentation_network}
Given the normal map $\mathbf{I}$ produced by BRGE, our network predicts candidate tooth masks and their identities without manual prompts.
We use the frozen image encoder of SAM2~\cite{Ravi_2025_ICLR} to extract image features $\mathbf{F}$ for mask decoding.
The query-to-prompt adapter, instance prediction heads, and trainable layers of the mask decoder are jointly optimized with supervision on the original dental surface.

\textbf{Query-to-prompt adapter.}
To represent multiple tooth candidates, we introduce $K$ learnable $d$-dimensional queries $\mathbf{Q}\in\mathbb{R}^{K\times d}$ shared across scans.
Two query transformer blocks update these queries through self-attention and feed-forward layers, yielding $\widehat{\mathbf{Q}}$.
Each updated query $\widehat{\mathbf{q}}_k$ is mapped to a sparse prompt embedding $\mathbf{p}_k$ by layer normalization and a learned linear projection.

\textbf{Mask decoding.}
The SAM2 mask decoder $D$ combines image features $\mathbf{F}$ with each prompt $\mathbf{p}_k$, yielding a candidate mask logit map $L_k$ and an image-conditioned mask token $\mathbf{t}_k$:
\begin{equation}
    \setlength\abovedisplayskip{6pt}
    \setlength\belowdisplayskip{6pt}
    (L_k,\mathbf{t}_k)=D(\mathbf{F},\mathbf{p}_k),
    \qquad k=1,\ldots,K.
    \label{eq:instance_decoding}
\end{equation}
Here, $L_k$ gives pixel-wise scores for the candidate region, while $\mathbf{t}_k$ provides a feature vector for subsequent tooth identification.

\textbf{Tooth identification.}
To identify each decoded tooth candidate, the base head sums identity logits predicted from the query $\widehat{\mathbf{q}}_k$ and mask token $\mathbf{t}_k$.
The region head complements this prediction by combining $\mathbf{t}_k$ with pooled regional image features and descriptors of region position and shape.
A two-layer Transformer models interactions among the resulting region representations before a classifier produces regional identity logits.
The regional and base logits are fused with a learned scalar weight to obtain the final identity logits $\mathbf{a}_k$ over the 16 tooth identities within an arch.
For candidates without assigned regions, the base prediction is used.



\subsection{Cross-Domain Supervision}
\label{sec:surface_supervision}
Unwrapping changes the image area occupied by different surface regions, so uniform pixel sampling can underrepresent locally compressed regions.
We therefore evaluate instance-matching costs and mask losses at sampled original vertices, using $\phi$ to compare image-domain predictions with their original-surface annotations.
For each training view, we sample $N$ retained vertices with coverage of every visible tooth and bilinearly evaluate the resized mask logits through $\phi$:
\begin{equation}
    \setlength\abovedisplayskip{6pt}
    \setlength\belowdisplayskip{6pt}
    s_k(\mathbf{x}_n)=\operatorname{Bilin}\!\left(\bar{L}_k,\phi(\mathbf{x}_n)\right),
    \label{eq:surface_mask_sampling}
\end{equation}
where $\bar{L}_k$ is $L_k$ resized to the geometric image grid and $\mathbf{x}_n$ is a sampled original vertex.
Hungarian matching assigns annotated teeth one-to-one to candidate queries, with unmatched queries supervised as background.
Its weighted cost combines BCE and soft Dice terms on the sampled mask probabilities $\sigma(s_k(\mathbf{x}_n))$ with an identity cross-entropy term from $\mathbf{a}_k$.

\input{sec/table_comparison}

\textbf{Training objective.}
The mask loss supervises matched candidates and suppresses unmatched predictions:
\begin{equation}
    \setlength\abovedisplayskip{6pt}
    \setlength\belowdisplayskip{6pt}
    \mathcal{L}_{\mathrm{mask}}
    =\alpha\mathcal{L}_{\mathrm{BCE}}
    +\beta\mathcal{L}_{\mathrm{Dice}}
    +\gamma\mathcal{L}_{\mathrm{bg}},
    \label{eq:surface_mask_loss}
\end{equation}
where $\mathcal{L}_{\mathrm{BCE}}$ and $\mathcal{L}_{\mathrm{Dice}}$ supervise matched masks at the sampled vertices, and $\mathcal{L}_{\mathrm{bg}}$ applies BCE with background targets to unmatched queries.
Mask-loss gradients propagate through bilinear sampling to image-domain predictions, with $\phi$ fixed during backpropagation.
Cross-entropy losses $\mathcal{L}_{\mathrm{id}}$ and $\mathcal{L}_{\mathrm{region}}$ supervise the final and regional identity predictions for eligible matched teeth.
An auxiliary classifier predicts signed tooth-order differences along the arch from paired region representations and relative descriptors, supervised by cross-entropy loss $\mathcal{L}_{\mathrm{gap}}$.
An auxiliary existence head maps $\widehat{\mathbf{q}}_k$ to a logit $e_k$.
Its BCE loss $\mathcal{L}_{\mathrm{exist}}$ uses positive targets for matched queries and negative targets for unmatched queries.
Both existence and tooth-order predictions serve as auxiliary supervision during training.
The overall objective is
\begin{equation}
    \setlength\abovedisplayskip{6pt}
    \setlength\belowdisplayskip{6pt}
    \begin{aligned}
    \mathcal{L}={}&\mathcal{L}_{\mathrm{mask}}
        +\lambda_{\mathrm{id}}\mathcal{L}_{\mathrm{id}}
        +\lambda_{\mathrm{region}}\mathcal{L}_{\mathrm{region}}\\
        &+\lambda_{\mathrm{gap}}\mathcal{L}_{\mathrm{gap}}
        +\lambda_{\mathrm{exist}}\mathcal{L}_{\mathrm{exist}}.
    \end{aligned}
    \label{eq:training_objective}
\end{equation}
Sampling and crop-dependent eligibility rules for identity costs and losses are provided in our publicly released codebase.

\textbf{3D inference.}
At inference, we sample mask logits at retained original vertices and assign each vertex to the highest-scoring query or background, whose logit is zero.
A vertex assigned to a query receives the tooth identity with the highest logit in $\mathbf{a}_k$.
Excluded vertices receive background labels, with all original vertices included in evaluation.

%% file: sec/table_comparison.tex
\begin{table*}[t]
    \centering
    \caption{Segmentation and identification on Teeth3DS and transfer to 3D-IOSSeg without target-dataset training.
    Values are percentages; bold and underlined entries mark the best and second-best results.}
    \label{tab:segmentation_comparison}
    \footnotesize
    \setlength{\tabcolsep}{2.5pt}
    \renewcommand{\arraystretch}{1.12}
    \resizebox{\textwidth}{!}{%
    \begin{tabular}{@{}l*{16}{c}@{}}
        \toprule
        & \multicolumn{12}{c}{Teeth3DS} & \multicolumn{4}{c}{3D-IOSSeg} \\
        \cmidrule(lr){2-13} \cmidrule(lr){14-17}
        & \multicolumn{6}{c}{Overall ($n=600$)}
        & \multicolumn{3}{c}{Complete ($n=352$)}
        & \multicolumn{3}{c}{Incomplete ($n=248$)}
        & \multicolumn{4}{c}{Overall} \\
        \cmidrule(lr){2-7} \cmidrule(lr){8-10} \cmidrule(lr){11-13} \cmidrule(lr){14-17}
        Method
        & OA$\uparrow$ & T-mIoU$\uparrow$ & B-IoU$\uparrow$ & Dice$\uparrow$
        & TIR$\uparrow$ & $\mathrm{TIR}_{=1}\uparrow$
        & T-mIoU$\uparrow$ & TIR$\uparrow$ & $\mathrm{TIR}_{=1}\uparrow$
        & T-mIoU$\uparrow$ & TIR$\uparrow$ & $\mathrm{TIR}_{=1}\uparrow$
        & OA$\uparrow$ & T-mIoU$\uparrow$ & B-IoU$\uparrow$ & Dice$\uparrow$ \\
        \midrule
        TSegNet~\cite{Cui_2021_MIA}
        & 80.47 & 63.49 & 32.76 & 70.28 & 90.21 & 65.50
        & 67.27 & 94.39 & 75.85
        & 58.13 & 84.27 & 50.81
        & 70.13 & 28.52 & 65.39 & 31.29 \\

        TSGCNet~\cite{Zhang_2021_CVPR}
        & 90.68 & 81.43 & 40.20 & 87.84 & 92.93 & 89.83
        & 83.62 & 95.27 & 95.17
        & 78.31 & 89.60 & \underline{82.26}
        & 83.48 & 63.52 & 67.53 & 70.87 \\

        iMeshSegNet~\cite{Wu_2022_TMI}
        & 83.21 & 69.40 & 29.64 & 78.14 & 92.84 & 70.33
        & 68.11 & 95.43 & 76.70
        & 71.24 & 89.16 & 61.29
        & 73.88 & 43.95 & 70.46 & 46.57 \\

        TeethGNN~\cite{Zheng_2023_TVCG}
        & 95.20 & 90.33 & 69.62 & 93.00 & 94.77 & 75.50
        & 92.96 & 97.70 & 84.09
        & 86.60 & 90.60 & 63.31
        & 88.19 & \underline{73.41} & \underline{83.86} & 77.58 \\

        ToothGroupNet~\cite{BenHamadou_2023_Challenge}
        & 95.12 & 90.27 & 69.47 & 92.57 & 96.29 & 88.50
        & 93.22 & 99.15 & 96.59
        & 86.08 & 92.22 & 77.02
        & \underline{89.10} & 72.84 & 82.87 & 77.82 \\

        DilatedToothSegNet~\cite{Krenmayr_2024_JIIM}
        & 93.42 & 86.63 & 51.25 & 91.30 & 96.53 & 88.67
        & 89.00 & 99.37 & \underline{98.01}
        & 83.27 & 92.49 & 75.40
        & 85.57 & 66.66 & 70.08 & 73.61 \\

        Point Transformer V3~\cite{Wu_2024_CVPR}
        & 94.50 & 89.22 & 69.35 & 90.59 & 96.26 & 88.83
        & 90.01 & 98.02 & 94.60
        & 88.09 & \underline{93.76} & 80.65
        & 79.14 & 54.77 & 70.36 & 59.60 \\

        CBANet~\cite{Jin_2025_CAG}
        & 92.68 & 86.34 & 47.44 & 90.91 & 96.44 & 87.50
        & 89.03 & \underline{99.53} & 96.31
        & 82.51 & 92.06 & 75.00
        & 85.62 & 69.85 & 80.14 & 74.32 \\

        3DTeethSAM~\cite{Lu_2026_AAAI}
        & \underline{95.28}
        & \underline{92.11}
        & \underline{70.23}
        & \underline{94.45}
        & \underline{97.01}
        & \underline{91.00}
        & \underline{94.43}
        & 99.30
        & \underline{98.01}
        & \underline{88.82}
        & 93.75
        & 81.05
        & 88.09
        & 73.13
        & 70.66
        & \underline{78.38} \\

        \midrule

        \textbf{GUTooth (Ours)}
        & \textbf{96.13}
        & \textbf{93.05}
        & \textbf{74.51}
        & \textbf{95.15}
        & \textbf{97.24}
        & \textbf{92.17}
        & \textbf{95.33}
        & \textbf{99.69}
        & \textbf{98.30}
        & \textbf{89.81}
        & \textbf{93.77}
        & \textbf{83.47}
        & \textbf{91.06}
        & \textbf{75.02}
        & \textbf{86.22}
        & \textbf{79.47} \\

        \bottomrule
    \end{tabular}%
    }
\end{table*}

%% file: sec/4_experiments.tex
\section{Experiments}
\label{sec:experiments}

\subsection{Data and Metrics}
\label{sec:data_preparation}
\label{sec:evaluation_metrics}
We conduct experiments on Teeth3DS~\cite{BenHamadou_2023_Challenge}, which contains 1,800 annotated upper- and lower-arch scans from 900 patients.
The patient-disjoint split contains 1,200 training scans and 600 test scans.
For each jaw, $T_1$--$T_{16}$ denote tooth identities including third molars, and $T_0$ denotes gingiva and background.
Cross-dataset evaluation applies the Teeth3DS-trained model to 179 meshes from 3D-IOSSeg~\cite{Li_2024_CBM}, comprising 90 upper and 89 lower arches, without target-dataset training.

Following 3DTeethSAM~\cite{Lu_2026_AAAI}, we evaluate segmentation using overall accuracy (OA), tooth-wise mean IoU (T-mIoU), boundary IoU (B-IoU), and Dice.
Segmentation scores are computed directly from predicted tooth identities on the original meshes and averaged across scans.
T-mIoU and Dice average over the ground-truth teeth present in each scan.
B-IoU compares predicted and ground-truth boundary-vertex sets, identified by label changes among the 10 nearest neighbors.
For identification, tooth identification rate (TIR) measures the fraction of centroid-matched tooth pairs with matching labels and normalized distance below 0.5; $\mathrm{TIR}_{=1}$ is the percentage of scans with TIR equal to one.
The 600 test scans are divided into Complete (352) and Incomplete (248) groups according to whether all 14 non-third-molar teeth are present.

\subsection{Experimental Settings}
\label{sec:experimental_settings}
GUTooth is implemented in PyTorch and initialized from pretrained SAM2.1 Hiera-B+~\cite{Ravi_2025_ICLR}.
BRGE encodes each scan into a $1024\times1024$ geometric image.
The network uses 24 learnable 128-dimensional queries and 256-dimensional prompt embeddings, with 8,192 original vertices sampled per training view for supervision.
Each query transformer block uses four attention heads and 512-dimensional feed-forward layers.
To reduce reliance on complete-arch geometry and fixed image positions, training combines full-arch and cropped views with spatial transformations, elastic deformation, and mild input perturbations.
Spatial transformations update the images and surface-to-image coordinates together.

Training runs on a single NVIDIA GeForce RTX 4090D GPU with a batch size of 4.
Optimization uses AdamW for 120 epochs with a weight decay of $0.01$.
Peak learning rates are $7\times10^{-4}$ for newly introduced modules and $10^{-4}$ for the SAM2 decoder, with five warm-up epochs followed by cosine decay.
The matching costs for BCE, Dice, and tooth-identity cross-entropy are weighted by $(1,2,0.25)$, respectively.
For mask supervision, we set $(\alpha,\beta,\gamma)=(1,2,0.1)$ in Eq.~\eqref{eq:surface_mask_loss}.
The loss weights in Eq.~\eqref{eq:training_objective} are set to $(\lambda_{\mathrm{id}},\lambda_{\mathrm{region}},\lambda_{\mathrm{gap}},\lambda_{\mathrm{exist}})=(0.3,0.3,0.1,0.5)$.
The main segmentation results use network predictions mapped to the original mesh vertices without additional post-processing.
Full implementation and training scripts are available in our public codebase.

\begin{figure*}[t]
    \centering
    \includegraphics[width=\textwidth]{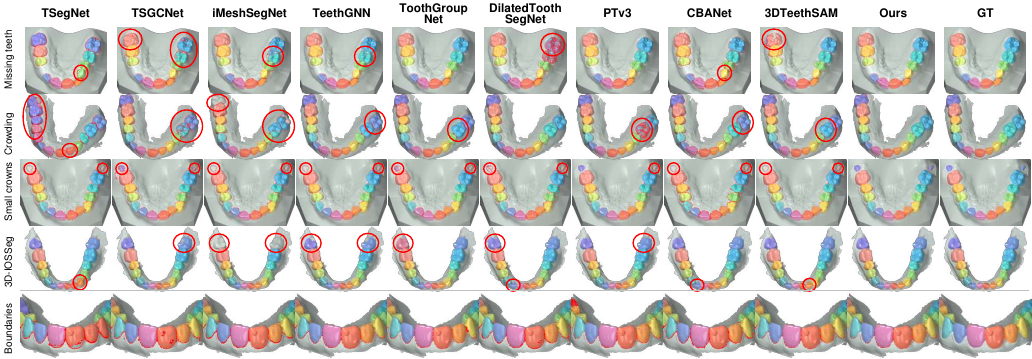}
    \caption{\textbf{Qualitative segmentation comparison.}
    The first three rows show Teeth3DS scans, and the fourth row shows a 3D-IOSSeg scan.
    The last row shows an additional Teeth3DS scan.
    Red dashed outlines highlight selected segmentation and tooth-labeling errors.}
    \label{fig:qualitative_comparison}
\end{figure*}

\subsection{Comparison with Existing Methods}
\label{sec:comparison}
Table~\ref{tab:segmentation_comparison} shows that GUTooth achieves the best segmentation and identification results on Teeth3DS.
Compared with 3DTeethSAM, it improves B-IoU by 4.28 percentage points and T-mIoU by 0.94 points, with the larger gain in B-IoU highlighting improved boundary delineation.
Identification performance also improves, with $\mathrm{TIR}_{=1}$ reaching 92.17\%, compared with 91.00\% for 3DTeethSAM.
GUTooth ranks first in T-mIoU, TIR, and $\mathrm{TIR}_{=1}$ in both the Complete and Incomplete groups.
In the Incomplete group, its $\mathrm{TIR}_{=1}$ of 83.47\% exceeds the strongest baseline, TSGCNet, by 1.21 percentage points, showing that its identification benefits extend to dentitions with missing teeth.

On 3D-IOSSeg, GUTooth also achieves the best results across all four segmentation metrics without target-dataset training.
This indicates that its segmentation advantages extend beyond the training dataset, supporting cross-dataset generalization.

As shown in Figure~\ref{fig:qualitative_comparison}, GUTooth produces more complete tooth regions and tooth labels more consistent with the ground truth in the illustrated missing-tooth and crowded scans.
The highlighted comparisons further show better retention of small tooth regions that are missed or incompletely segmented by several baselines.
The following ablations examine how boundary-relaxed unwrapping and original-surface matching and supervision contribute to these improvements.

\subsection{Ablation Studies}

\begin{table}[t]
    \centering
   \caption{Geometric quality and computational cost of surface unwrapping.
    $D_{\mathrm{conf}}$ and $D_{\mathrm{area}}$ measure conformal~\cite{Floater_2005_Parameterization} and normalized area~\cite{Choi_2020_SIIMS} distortion; $R_{\mathrm{ov}}$ and $R_{\mathrm{bc}}$ denote surface overlap and boundary-band cross-label overlap (\%), respectively.}
    \label{tab:bru_distortion}
    \footnotesize
    \setlength{\tabcolsep}{3pt}
    \resizebox{\columnwidth}{!}{%
    \begin{tabular}{@{}lccccc@{}}
        \toprule
        Method & $D_{\mathrm{conf}}\downarrow$ & $D_{\mathrm{area}}\downarrow$ & $R_{\mathrm{ov}}$(\%)$\downarrow$ & $R_{\mathrm{bc}}$(\%)$\downarrow$ & Time (s/scan)$\downarrow$ \\
        \midrule
        BFF~\cite{Sawhney_2017_TOG} & \underline{1.489} & \underline{0.598} & 2.321 & 3.216 & 3.060 \\
        SLIM~\cite{Rabinovich_2017_TOG} & 2.189 & 0.618 & 3.476 & 6.374 & 4.946 \\
        SCAF~\cite{Jiang_2017_TOG} & 2.316 & 0.655 & 3.501 & 6.406 & 7.115 \\
        MVC~\cite{Floater_2003_MVC} & 3.525 & 0.674 & \underline{0.798} & \underline{0.187} & \textbf{0.102} \\
        BRGE & \textbf{1.210} & \textbf{0.427} & \textbf{0.277} & \textbf{0.107} & \underline{0.180} \\
        \bottomrule
    \end{tabular}%
    }
\end{table}

\begin{figure}[t]
    \centering
    \includegraphics[width=\columnwidth]{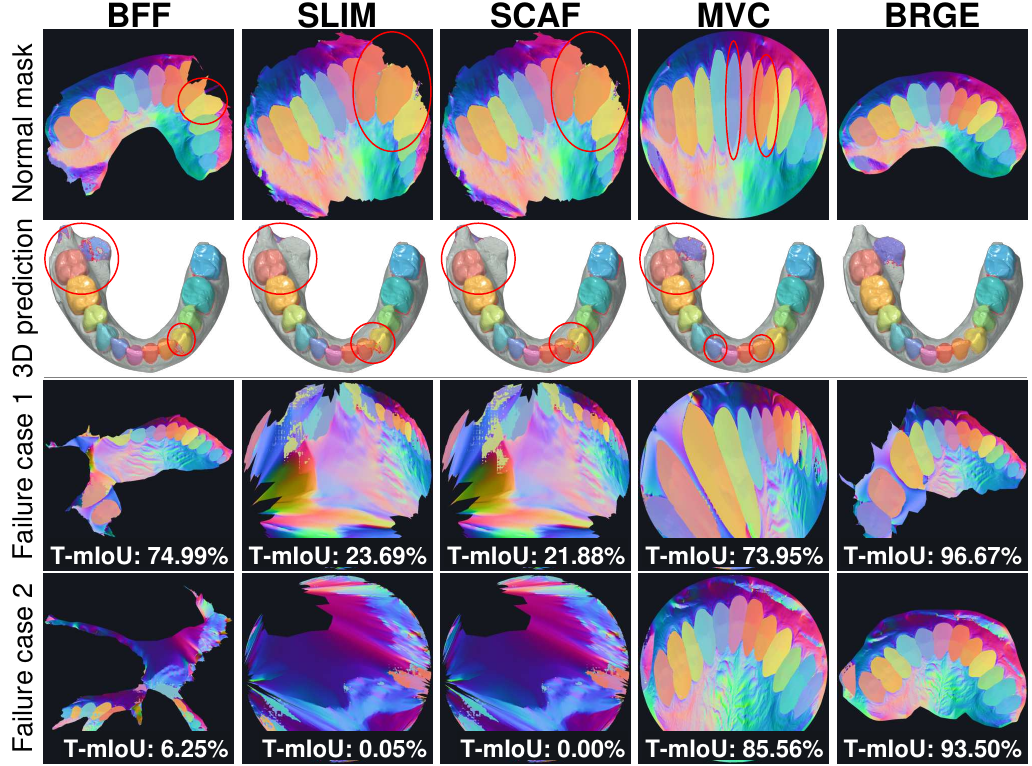}
    \caption{\textbf{Unwrapping comparison.}
    Unwrapped representations and surface predictions (top), followed by two examples with per-scan T-mIoU (bottom).
    Red points mark boundary-band label errors; circles highlight selected regions.}
    \label{fig:unwrapping_ss}
\end{figure}

\paragraph{Unwrapping and supervision.}
\begin{figure}[t]
    \centering
    \includegraphics[width=\linewidth]{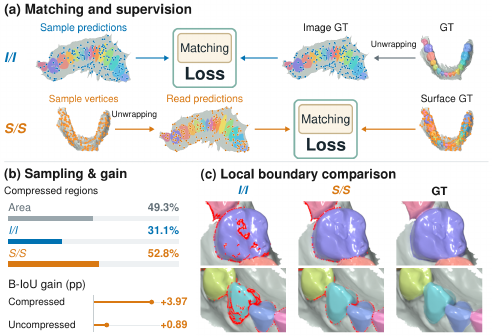}
    \caption{Surface-domain supervision. (a) \textit{I/I} and \textit{S/S} mechanisms. (b) Sampling shares and B-IoU gains (\textit{S/S} minus \textit{I/I}). (c) Local comparisons; red points indicate boundary-band label errors.}
    \label{fig:supervision_compression_mechanism}
\end{figure}
Table~\ref{tab:bru_distortion} compares BRGE with BFF, SLIM, SCAF, and Direct MVC in geometric quality and computational cost, using a shared proxy and original-surface normals.
BRGE achieves the lowest distortion and overlap across all four geometric measures, with only 0.277\% surface overlap and 0.107\% boundary-band cross-label overlap.
It requires 0.180~s per scan, less than BFF, SLIM, and SCAF.
With original-surface matching and mask supervision fixed, Table~\ref{tab:ablation_framework} shows that BRGE also achieves the best results across all six task metrics.
Compared with Direct MVC, it improves T-mIoU, B-IoU, and $\mathrm{TIR}_{=1}$ by 3.95, 9.26, and 12.17 percentage points, respectively.
Figure~\ref{fig:unwrapping_ss} complements these results, showing more complete tooth regions and fewer boundary-labeling errors with BRGE in the illustrated scans.

With BRGE fixed, moving both instance matching and mask supervision from image pixels to original vertices improves B-IoU by 2.62 percentage points and $\mathrm{TIR}_{=1}$ by 5.17 points.
The corresponding B-IoU gain with Direct MVC is 0.58 points, supporting the combined representation and training design.
Changing either domain alone under BRGE yields smaller gains in these two metrics.
Figure~\ref{fig:supervision_compression_mechanism} further examines this effect in compressed regions, which account for 49.3\% of the surface area but only 31.1\% of image-domain samples.
Original-surface sampling increases their sampling share to 52.8\%.
Correspondingly, B-IoU improves by 3.97 percentage points in compressed regions and 0.89 points in uncompressed regions.
These observations link improved training coverage of compressed regions to more accurate boundary delineation.

\label{sec:ablation_studies}
\begin{table}[t]
    \centering
    \caption{Ablation of BRGE, instance-matching domain, and mask-supervision domain on Teeth3DS.
    $I$ denotes valid image pixels and $S$ denotes original mesh vertices.}
    \label{tab:ablation_framework}
    \scriptsize
    \setlength{\tabcolsep}{2.5pt}
    \resizebox{\columnwidth}{!}{%
    \begin{tabular}{@{}lcc*{6}{c}@{}}
        \toprule
        Unwrapping & Matching & Mask loss & OA$\uparrow$ & T-mIoU$\uparrow$ & B-IoU$\uparrow$ & Dice$\uparrow$ & TIR$\uparrow$ & $\mathrm{TIR}_{=1}\uparrow$ \\
        \midrule
        BFF & $S$ & $S$ & 91.27 & 84.82 & 66.65 & 87.63 & 92.80 & 79.50 \\
        SLIM & $S$ & $S$ & 85.24 & 74.38 & 61.37 & 77.16 & 86.45 & 64.50 \\
        SCAF & $S$ & $S$ & 84.87 & 73.75 & 60.94 & 76.56 & 85.90 & 63.00 \\
        MVC & $I$ & $I$ & 93.35 & 87.95 & 64.67 & 91.57 & 93.27 & 80.00 \\
        MVC & $S$ & $S$ & 93.78 & 89.10 & 65.25 & 92.56 & 93.40 & 80.00 \\
        BRGE & $I$ & $I$ & \underline{95.26} & 91.71 & 71.89 & 93.63 & 94.01 & 87.00 \\
        BRGE & $I$ & $S$ & 95.22 & \underline{91.74} & \underline{72.15} & 93.63 & \underline{94.67} & 87.67 \\
        BRGE & $S$ & $I$ & 95.18 & 91.58 & 72.09 & \underline{93.71} & 94.65 & \underline{88.50} \\
        \midrule
        BRGE & $S$ & $S$ & \textbf{96.13} & \textbf{93.05} & \textbf{74.51} & \textbf{95.15} & \textbf{97.24} & \textbf{92.17} \\
        \bottomrule
    \end{tabular}%
    }
\end{table}

\paragraph{Design choices.}
Table~\ref{tab:ablation_network} evaluates network design and data augmentation using segmentation and identification metrics.
\emph{w/o Learned Prompt Projection} replaces the trainable affine projection with a fixed linear map.
\emph{w/o Decoder Adaptation} freezes all SAM2 parameters while training the query-to-prompt adapter and instance prediction heads.
\emph{w/o Region Identity Branch} removes regional features, cross-instance interaction, logit fusion, and the associated auxiliary supervision, retaining the base identity head.
\emph{w/o Extra Queries} replaces 24 flexibly matched instance queries with 16 queries assigned to fixed tooth identities.
\emph{w/o Data Augmentation} trains on unaugmented geometric images.
\emph{w/o Task-Specific Adaptation}$^\dagger$ evaluates pretrained SAM2 without additional training using ground-truth point prompts as a control.

Decoder adaptation has the largest effect on B-IoU and $\mathrm{TIR}_{=1}$ among the trained configurations, highlighting the importance of adapting mask decoding to dental geometry.
Learning the prompt projection further improves B-IoU by 2.34 percentage points.
The region identity branch increases $\mathrm{TIR}_{=1}$ by 9.00 points, directly supporting its role in tooth identification.
The 24-query configuration with flexible matching improves $\mathrm{TIR}_{=1}$ by 10.17 points over the 16 fixed tooth-specific queries.
Data augmentation further improves segmentation and identification.
Even with ground-truth point prompts, unadapted SAM2 remains below the full model in segmentation performance, supporting task-specific adaptation.

\begin{table}[t]
    \centering
    \caption{Ablation of network design choices and data augmentation on Teeth3DS.
    $^\dagger$ denotes the pretrained SAM2 control with ground-truth point prompts; its GT-assisted identification scores are excluded from best/second-best ranking.}
    \label{tab:ablation_network}
    \scriptsize
    \setlength{\tabcolsep}{3pt}
    \resizebox{\columnwidth}{!}{%
    \begin{tabular}{@{}l*{6}{c}@{}}
        \toprule
        Setting & OA$\uparrow$ & T-mIoU$\uparrow$ & B-IoU$\uparrow$ & Dice$\uparrow$ & TIR$\uparrow$ & $\mathrm{TIR}_{=1}\uparrow$ \\
        \midrule
        \textit{w/o Learned Prompt Projection} & 95.11 & 92.08 & 72.17 & 94.20 & 94.02 & 82.83 \\
        \textit{w/o Decoder Adaptation} & 90.13 & 84.00 & 49.72 & 89.72 & 69.36 & 38.17 \\
        \textit{w/o Region Identity Branch} & 92.76 & 87.23 & 58.88 & 91.34 & 94.12 & 83.17 \\
        \textit{w/o Extra Queries} & \underline{95.75} & \underline{92.39} & \underline{73.90} & \underline{94.50} & 94.44 & 82.00 \\
        \textit{w/o Data Augmentation} & 95.64 & 92.13 & 73.52 & 94.43 & \underline{95.01} & \underline{85.50} \\
        \textit{w/o Task-Specific Adaptation$^\dagger$} & 95.28 & 91.53 & 67.42 & 94.49 & 100.00$^\dagger$ & 100.00$^\dagger$ \\
        \midrule
        \textbf{Full Model (Ours)} & \textbf{96.13} & \textbf{93.05} & \textbf{74.51} & \textbf{95.15} & \textbf{97.24} & \textbf{92.17} \\
        \bottomrule
    \end{tabular}%
    }
\end{table}

\subsection{Computational Efficiency}
\label{sec:computational_efficiency}
Table~\ref{tab:computational_efficiency} compares trainable parameter counts, training and inference times, and peak inference GPU memory under the hardware setup in Sec.~\ref{sec:experimental_settings}.
Inference time is averaged over the 600 Teeth3DS test scans with a batch size of one.
For GUTooth, prediction runs from loading prepared geometric images to saving image-domain outputs, with geometric preprocessing and surface back-projection outside this interval.

\begin{figure}[t]
    \centering
    \includegraphics[width=\columnwidth]{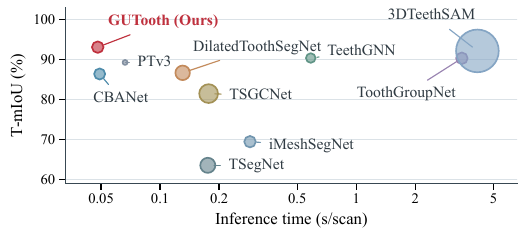}
    \caption{\textbf{Accuracy--efficiency comparison on Teeth3DS.}
    T-mIoU versus inference time (s/scan; log scale).
    Bubble areas are proportional to peak GPU memory usage during inference.
    PTv3 denotes Point Transformer V3.}
    \label{fig:efficiency_tradeoff}
\end{figure}

GUTooth uses 4.54 million trainable parameters and takes 0.1886~s per training step.
Prepared-input prediction takes 0.0481~s per scan, with a peak inference memory usage of 1.24~GiB.
Compared with CBANet, GUTooth improves T-mIoU by 6.71 percentage points at a similar inference time (0.0492~s per scan for CBANet).
Figure~\ref{fig:efficiency_tradeoff} shows this favorable accuracy--prediction-cost trade-off.
The single-image representation allows tooth instances across the full arch to share the same encoded image features.

\begin{table}[t]
    \centering
    \caption{Computational efficiency.
    Train. Params: trainable parameters; Train/Infer: training time per optimization step and inference time per scan; Infer. Mem.: peak GPU memory during inference.}
    \label{tab:computational_efficiency}
    \footnotesize
    \setlength{\tabcolsep}{2pt}
    \resizebox{\columnwidth}{!}{%
    \begin{tabular}{@{}lccc@{}}
        \toprule
        Method & Train. Params (M)$\downarrow$ & Train/Infer (s/step)$\downarrow$ & Infer. Mem. (GiB)$\downarrow$ \\
        \midrule
\mbox{TSegNet} & \underline{2.13} & \mbox{\textbf{0.0971} / 0.1750} & 2.10 \\
\mbox{TSGCNet} & 4.13 & \mbox{0.9221 / 0.1767} & 3.25 \\
\mbox{iMeshSegNet} & 2.72 & \mbox{1.1608 / 0.2872} & 1.22 \\
\mbox{TeethGNN} & \textbf{1.12} & \mbox{1.1151 / 0.5858} & \underline{0.85} \\
\mbox{ToothGroupNet} & 15.73 & \mbox{0.5808 / 3.4503} & 1.24 \\
\mbox{DilatedToothSegNet} & 3.94 & \mbox{0.3261 / 0.1303} & 1.95 \\
\mbox{Point Transformer V3} & 46.17 & \mbox{0.3007 / 0.0663} & \textbf{0.23} \\
\mbox{CBANet} & 3.09 & \mbox{0.1894 / \underline{0.0492}} & 1.14 \\
\mbox{3DTeethSAM} & 68.22 & \mbox{0.2726 / 4.1407} & 16.80 \\
\midrule
\mbox{\textbf{GUTooth (Ours)}} & 4.54 & \mbox{\underline{0.1886} / \textbf{0.0481}} & 1.24 \\

        \bottomrule
    \end{tabular}%
    }
\end{table}

\subsection{Limitations}
\label{sec:limitations}

Although BRGE reduces geometric distortion, residual overlap and compression can still obscure fine boundary details.
These effects can also co-occur with boundary truncation, gingival leakage, and fragmentation.
These observations motivate local surface refinement and improved component selection to retain valid tooth regions in fragmented scans.

%% file: sec/5_conclusion.tex
\section{Conclusion}
\label{sec:conclusion}

We presented GUTooth, a framework for full-arch 3D tooth segmentation and identification from a single geometric image.
BRGE combines proxy-based parameterization with original-surface encoding to construct a normal map with reduced boundary-induced distortion and explicit surface correspondences.
These correspondences support instance matching and mask supervision at sampled original vertices, reducing the influence of uneven pixel coverage on training.
Experiments demonstrate leading segmentation and identification results on Teeth3DS, with improved tooth-boundary delineation and a favorable balance between accuracy and prediction cost.
The model also transfers effectively to 3D-IOSSeg without target-dataset training.
Our findings support jointly designing geometric representations and original-surface training to adapt pretrained 2D segmentation models to 3D dental geometry.